\documentclass[10pt,twocolumn,letterpaper]{article}

\usepackage{cvpr}              

\usepackage[T1]{fontenc} 
\usepackage{cuted}
\usepackage{caption}
\usepackage{multirow}
\usepackage{xspace}
\usepackage{tikz}
\usepackage{dsfont}
\usetikzlibrary{arrows.meta,calc}

\newcommand{\dg}{\ensuremath{^\circ}}

\definecolor{cloth}{HTML}{7FA88B}
\definecolor{rail}{HTML}{8A7058}
\definecolor{pocket}{HTML}{1E1E1E}
\definecolor{cueblue}{HTML}{2A78D6}
\definecolor{objorange}{HTML}{EB6834}
\definecolor{objgray}{HTML}{C3C2B7}
\definecolor{cuewood}{HTML}{C8A165}
\definecolor{inkgray}{HTML}{52514E}

\definecolor{cvprblue}{rgb}{0.21,0.49,0.74}
\usepackage[pagebackref,breaklinks,colorlinks,allcolors=cvprblue]{hyperref}
\usepackage{caption}
\def\confName{CVPR}
\def\confYear{2027}

\title{PoolBot: A Humanoid Robot for Playing Complete Racks of Pool}

\author{Haotian Meng~~
Ting Huang~~
Mingju Gao~~
Hao Tang$^\dag$ \\[0.5em]
School of Computer Science, Peking University~~\\[0.4em]
\small
$^\dag$Corresponding author: bjdxtanghao@gmail.com.
}

\begin{document}
\maketitle
\begin{strip}
\vspace{-1.5cm}
\centering
\includegraphics[width=\linewidth]{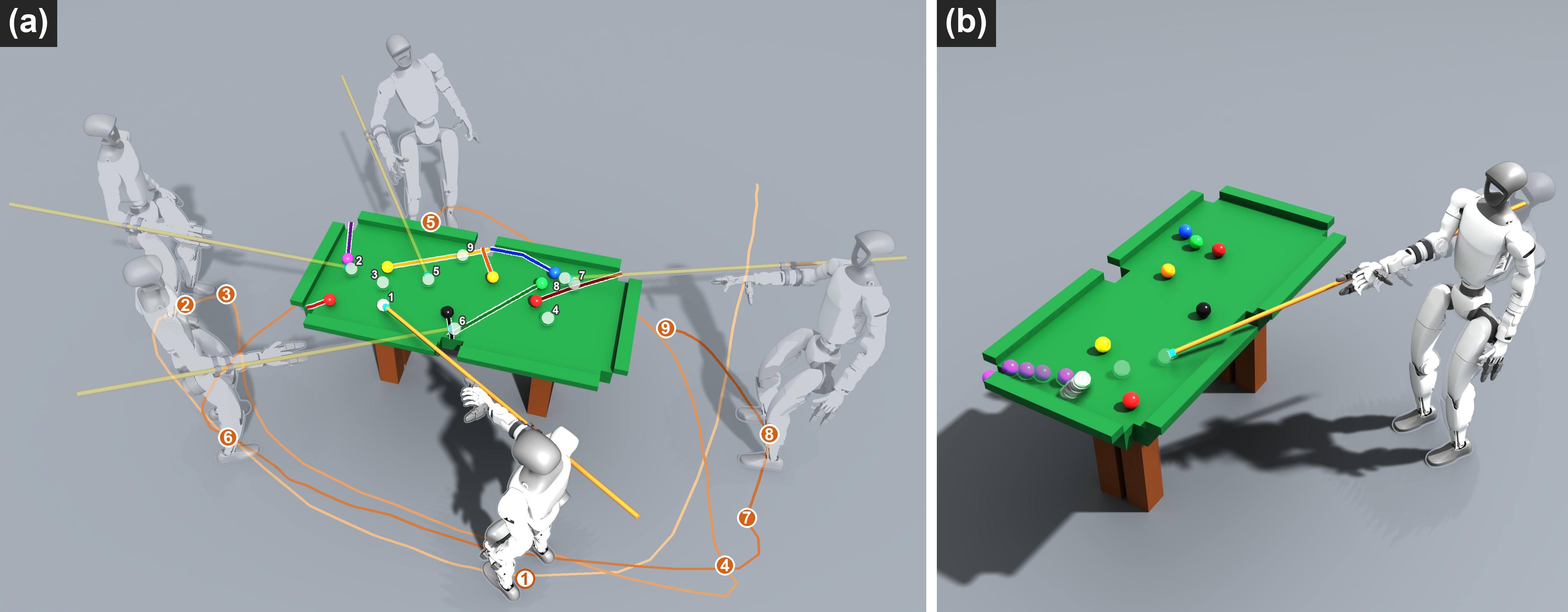}
\captionsetup{hypcap=false}
\captionof{figure}{\textbf{PoolBot plays a complete game.} A Unitree G1 humanoid with a cue mounted on its right
forearm walks between strikes and pots all eight object balls in nine strikes. Seven of its eight called pots go in,
and the safety shot at strike~7 also pots a ball.
(a)~The whole game. Numbered discs on the floor mark the robot's stance at each strike, and the orange line is the
pelvis path, light to dark over time. Each ball's path on the cloth is drawn in its colour. The cue ball is drawn
where it lay at each strike, numbered by strike and faded for strikes 2--9. The robot is drawn solid at strike~1 and
faded at strikes 2, 5, 6 and 8.
(b)~Strike~1, a called pot of ball~4: the backswing (faded), the robot at contact, and the cue ball and ball~4 until
ball~4 drops into the pocket, fainter at earlier times.
Both panels are composited from frames rendered offline from the recorded simulation states; the clamp that joins
the cue to the forearm is drawn by the renderer.}
\captionsetup{hypcap=true}
\label{fig:teaser}
\vspace{-0.3cm}
\end{strip}

\begin{abstract}
Humanoid robots have made rapid progress in locomotion and whole-body control, but still struggle with tasks that
combine moving around a scene with precise tool use. Pool is one such task: a small error in the cue ball's launch
direction makes the object ball miss the pocket, and before each shot the robot must walk to a spot from which it can
strike without the cue touching the table or other balls. To address these challenges, we present PoolBot, a hierarchical framework that integrates
an execution-aware shot planner with reinforcement learning (RL) policies for walking and striking. The planner determines the next shot, specified by the launch direction and speed of the cue ball, together with the
base pose from which the robot plays it. It keeps only shots that pass a kinematic feasibility check and ranks them by
Monte Carlo simulation under launch errors larger than those of the striking policy. A goal-conditioned walking policy
moves the robot to the planned base pose, and a striking policy, trained as an RL residual on a scripted stroke,
executes the commanded launch with a forearm-mounted cue.
On a simulated Unitree G1, the striking policy achieves median launch errors of 0.10\dg{} in direction and 5\,mm/s in
speed, and the full system clears all eight object balls in 79.1\% of 512 held-out random layouts. To our knowledge,
this is the first system in which a humanoid robot plays complete games of pool, walking between shots.
\href{https://github.com/Alice-in-oven/PoolBot}{Code}.
\end{abstract}
    
\section{Introduction}
\label{sec:intro}

Humanoid robots have made fast progress in learned locomotion~\cite{rudin2022learning}, general motion
tracking~\cite{liao2025beyondmimic,chen2025gmt,ze2025twist} and whole-body teleoperation~\cite{he2024omnih2o}, and
they now play table tennis~\cite{su2025hitter,hu2026pace,ren2026smash},
badminton~\cite{liu2025humanoidbadminton,chen2026badminton} and soccer~\cite{haarnoja2024soccer,robonaldo2026}. In
these sports, the hard part is reaching the ball in time, and a moderate error in the return direction is tolerated.

Pool is the opposite. The ball lies still and the player has time to walk around the table and aim, but the shot must be precise. For a humanoid, this raises three challenges. (a)~\emph{Precision from a floating base.} Even a small error in the cue ball's launch direction can send the object ball wide of the pocket.
A humanoid must strike this accurately while keeping its balance on two legs. 
(b)~\emph{Tightly constrained strokes.} The cue must pass over the rails without touching the table surface or any ball other than the cue ball. When the cue ball lies near a cushion or another ball, these limits rule out many cue angles and standing spots. As each shot changes the ball layout, the robot must choose a feasible shot and a suitable stance repeatedly to clear all eight object balls.
 (c)~\emph{Reward design for learning to strike from scratch.} When the stroke is trained with reinforcement learning
(RL), the reward should score its outcome, that is, the direction and speed of the cue ball after it is struck. To
produce this outcome, the robot must raise the cue, bring it down next to the ball, aim, draw it back and push it
forward, ending with the cue tip hitting the cue ball accurately. Early in training, the policy seldom completes this
sequence and so receives little reward. Meanwhile, the cue moves close to the table, where a small error is enough for
it to touch the table surface or move the cue ball, and both are penalized. As a result, the policy learns to keep the
cue away from the ball.

\begin{figure*}[t]
\centering
\includegraphics[width=\textwidth]{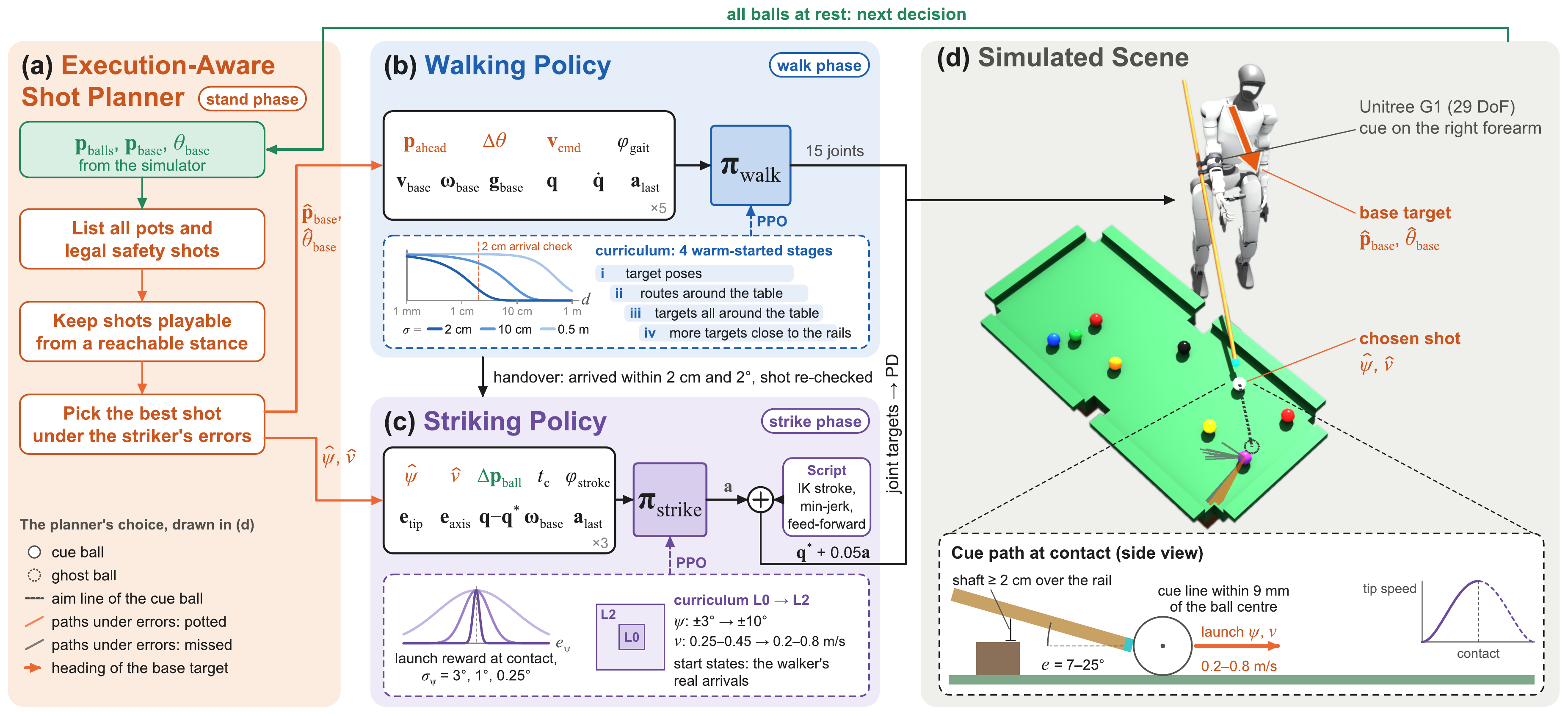}
\caption{\textbf{System overview.} (a)~The execution-aware planner lists pots and safety shots, keeps those the
robot can play from a reachable stance, and picks the best under simulated launch errors; the top view, to scale, shows a
planned pot. Planner outputs are orange and simulator states green. (b)~The walking policy brings the robot to the
base target. (c)~The striking policy adds an RL residual to a scripted stroke, while the legs follow a frozen walking
policy with a small residual. (d)~The simulated scene, with a side view of the cue path at contact.}
\label{fig:system}
\vspace{-0.6cm}
\end{figure*}

To address these challenges, we propose PoolBot, a hierarchical framework that couples a model-based shot planner with RL
policies for whole-body control. At the high level, the planner selects the next shot and the base
pose from which the robot plays it. At the low level, a goal-conditioned walking policy brings the robot to this pose,
and a striking policy executes the stroke. For~(a), the striking policy is rewarded on the direction and speed of the
cue ball at launch, and the planner scores each candidate shot by simulating it under launch errors
larger than those of the striking policy. For~(b), the planner is \emph{execution-aware}: it keeps only shots whose stroke passes a kinematic
check from a reachable base pose, including the clearance of the cue over the table edges and around the other balls.
It re-checks the shot from the pose the robot actually reaches, replans after every shot, and plays a safety
shot when no pot is likely to succeed. For~(c), the striking policy learns a
residual~\cite{silver2018residual,johannink2019residual} on a scripted stroke that already brings the cue to the ball
and onto the shot line, so the launch reward is obtained from the start of training and RL only has to correct the
remaining error.

We evaluate PoolBot on a simulated Unitree G1 humanoid that plays complete games from random layouts in a single
physics scene, without resets between shots. Our contributions are:
\begin{itemize}
\item We propose PoolBot, a hierarchical framework that integrates an execution-aware shot planner with RL policies for
whole-body walking and striking. To our knowledge, it is the first system in which a humanoid robot plays complete
games of pool, walking between shots.
\item We train the striking policy as a residual on a scripted stroke, which makes a reward on the cue ball's launch
learnable. The policy launches the cue ball with median errors of 0.10\dg{} in direction and 5\,mm/s in speed over
0.2--0.8\,m/s. In ablations, a policy trained without the scripted stroke never learns to strike, and removing the
feed-forward torques of the script lowers the precision on every seed.
\item The robot clears all eight object balls in 79.1\% of 512 held-out random layouts. Against ideal launches it
loses 14 points, and its launch errors explain almost none of this gap.
\end{itemize}

\section{Related Work}
\label{sec:related}

\noindent\textbf{Robotic and computational billiards.}
Pool-playing robots have been built on gantry platforms with overhead cameras~\cite{greenspan2008toward} and as
dual-arm robots on a wheeled base~\cite{nierhoff2011playing,nierhoff2012strategic,nierhoff2016robotic}. Computational
billiards studies shot selection under execution noise with physics simulators~\cite{archibald2010computational,
leckie2006event}, and Fragkiadaki \etal~\cite{fragkiadaki2016billiards} learned to predict billiard-ball
motion from images. Our planner follows this line and scores shots by Monte Carlo simulation under a noise model, here
set somewhat larger than the errors of a learned humanoid striker. Unlike these robots, which reach the table from a fixed or wheeled
base, a legged humanoid must walk to every shot and keep its balance while it strikes, so our planner also decides
where the robot stands.

\noindent\textbf{Humanoid whole-body control and sports.}
Learning-based humanoid control builds on massively parallel simulation~\cite{mittal2023orbit,rudin2022learning} and
motion imitation~\cite{peng2018deepmimic}, and policies now track diverse human motions~\cite{liao2025beyondmimic,
chen2025gmt,ze2025twist,cheng2024expressive,he2024omnih2o}. Ball sports have become a demanding test for such
controllers. HITTER~\cite{su2025hitter} combines a model-based planner with an RL whole-body controller to play table
tennis on a Unitree G1; PACE~\cite{hu2026pace} and SMASH~\cite{ren2026smash} learn whole-body table tennis end to
end; humanoid badminton has been learned with and without human motion~\cite{liu2025humanoidbadminton,
chen2026badminton}; and learned soccer skills range from agile bipedal play~\cite{haarnoja2024soccer} to G1
shooting~\cite{robonaldo2026}. Legged manipulators play badminton~\cite{ma2025badminton}, and fixed-base arms play table
tennis~\cite{mulling2013learning} at an amateur human level~\cite{dambrosio2023robotic,dambrosio2025achieving}. We follow HITTER's split between a model-based planner and a
learned controller. Our task asks something different of the controller: precision and long sequences of shots rather
than fast reactions.

\noindent\textbf{Residual learning.}
Residual policy learning improves a hand-designed controller with a learned correction~\cite{silver2018residual,
johannink2019residual}. In manipulation, residual policies have been trained on top of classical controllers for
industrial insertion~\cite{schoettler2020deep}, of movement primitives learned from demonstration~\cite{davchev2022residual}
and of behaviour-cloned policies for precise assembly~\cite{ankile2024imitation}. TossingBot~\cite{zeng2020tossingbot}
learns a residual on the release velocity of a ballistic throwing controller, and in legged locomotion a policy can
modulate and correct a trajectory generator~\cite{iscen2018policies}. On humanoids, residual policies adapt a general
motion tracker to object interaction~\cite{zhao2025resmimic} and keep a tray level while a walking controller moves the
robot~\cite{huang2026steadytray}, and ASAP~\cite{he2025asap} learns a residual action model to align simulated with
real-world dynamics. We apply residual learning to a whole-body stroke built from inverse kinematics and a minimum-jerk
profile~\cite{flash1985coordination}.

\section{Methodology}
\label{sec:method}

\subsection{System Overview}
\label{sec:overview}

PoolBot combines a model-based shot planner with two learned policies, one for walking and one for striking
(\cref{fig:system}). We simulate a Unitree G1 humanoid with 29 actuated joints~\cite{unitreeg1} in Isaac
Lab~\cite{mittal2023orbit}, with PhysX stepping at 200\,Hz. Both policies run at 50\,Hz and output joint position
targets that are tracked by PD controllers. We mount a rigid cue, 1.45\,m long with a 9\,mm radius, on the right
forearm, 7.4\,cm off the forearm axis. The cue is positioned by seven joints: the three waist joints, the three
shoulder joints and the elbow. We refer to these joints as the \emph{chain}.

During a game, the robot cycles through a stand phase, a walk phase and a strike phase. In the stand phase, the
walking policy keeps the robot standing still. Once all balls have come to rest, the planner selects a shot together
with a \emph{base target}, the pelvis position and heading from which the shot is to be played.
In the walk phase, the walking policy moves the robot to the base target. The robot has arrived
when it is within 2\,cm and 2\dg{} of the target and has remained nearly still for 1\,s. The shot is then checked again from the actual pelvis pose and is either passed to the striking policy or returned to the planner. In the strike phase, the striking policy plays a single stroke and returns the robot to its
standing posture. A game ends once all eight object balls are potted. It ends early if the robot scratches by pocketing the cue ball or sending it off the table, if the planner finds no playable shot, or if the robot falls. We also stop a game after 40 strikes, 480\,s, or three consecutive replans.

\subsection{Execution-Aware Shot Planner}
\label{sec:planner}

The planner runs whenever the balls come to rest. It reads the ball positions from the simulator, as perception is outside the scope of this work, and returns a base target together with a shot: either a pot, which calls an object ball and a pocket, or a safety shot, which does not try to pot a ball and is played when no pot is good enough.

\subsubsection{Candidate Shots}
\label{sec:candidates}
For every pair of object ball and pocket, the planner places the ghost ball, the cue ball's position at contact,
$2R$ behind the object ball on the line from the centre of the pocket mouth through the object ball, where $R$ is the
ball radius. The pair becomes a candidate if the cut angle between the cue ball's path to the ghost ball and the
object ball's path to the pocket is at most 75\dg, nothing blocks either path, the object ball can reach the pocket,
and the cue can pass over the rail behind the cue ball at an elevation of at most 15\dg, within the striker's range of
7--25\dg. The lowest cue elevation above the cloth that clears the rail by $m=1$\,cm is
\begin{equation}
e_{\min} = \arctan\frac{h_\text{rail}-R+r_\text{cue}+m}{d-R},
\label{eq:elev}
\end{equation}
where $h_\text{rail}$ is the rail height, $r_\text{cue}$ the cue radius and $d$ the distance from the cue ball's centre
to that cushion.

The planner also keeps only the shots that the robot can play. It places base targets so that the cue ball lies
1.04--1.22\,m ahead of the pelvis and 0.14--0.35\,m to its right, with the launch direction within $\pm 8\dg$ of the
heading, a little inside the range the striker was trained on. It tries up to six base targets per shot and keeps the
shot if one of them passes the striker's kinematic check (\cref{sec:striker}).

\subsubsection{Scoring Under the Striker's Errors}
\label{sec:scoring}
The planner prefers shots that still succeed when the stroke is slightly off. It scores each candidate by the fraction
of 64 simulated shots that succeed, each with a small random error added to the commanded launch. A shot succeeds when the cue ball hits the called ball first, the called ball is potted, and the cue ball stops on
the table at least 4\,cm from every cushion. The last condition keeps the next stroke playable: from a cue ball close
to a cushion, the cue must rise steeply to pass over the rail, and many stroke directions are ruled out. The direction error is Gaussian with standard deviation 0.6\dg{} and the speed error with
0.02\,m/s. Both are larger than those of the final striking policy, which leaves a safety margin.

Only the six candidates ranked highest by a closed-form pot probability (supplementary \cref{sec:s-planner}) are
simulated. Each is simulated at three launch speeds of the cue ball, 0.3, 0.4 and 0.5\,m/s, which is the speed the striker
is commanded to give the cue ball, and the planner keeps the speed with the highest score. All candidates and speeds
use the same 64 errors, so their scores can be compared directly. The best candidate and speed are scored again with
128 errors and played unless the score is below 0.4 (\cref{sec:safety}).

\subsubsection{Safety Shots}
\label{sec:safety}
When no pot is good enough, the planner plays a safety shot, which passes the same kinematic check as a pot. It
prefers shots in which the cue ball meets an object ball first and a ball then reaches a cushion or a pocket. Such a
shot is accepted if it does so in at least 75\% of the simulated shots and neither pots the cue ball nor leaves it
within 4\,cm of a cushion. Among the accepted shots, those that leave a pot for the next turn come first. The planner
also gives up a pot whose score is below 0.4 for such a shot that leaves a pot, but at most twice in a row.

\subsection{Learning-Based Controllers}
\label{sec:control}
PoolBot uses two learned policies. The walking policy brings the robot from wherever the last shot left it to the
base target chosen by the planner, and the striking policy then plays the stroke from where the robot stands. The walking policy is rewarded for arriving far more precisely than the 2\,cm and 2\dg{} arrival check requires.
 The striking
policy is trained from the states in which the walking policy actually arrives. Both policies are trained in Isaac
Lab~\cite{mittal2023orbit} with PPO~\cite{schulman2017ppo}, and their critics receive noise-free and privileged
observations, as in asymmetric actor-critic training~\cite{pinto2018asymmetric}. Actors and critics are MLPs with
hidden layers of 512, 256 and 128 units.

\subsubsection{Walking Policy}
\label{sec:walker}
\noindent\textbf{Task.} The walking policy controls the 12 leg joints and the 3 waist joints. The arms carry the cue and
are held at a fixed posture. As in goal-reaching locomotion~\cite{rudin2022advanced,he2024abs}, the policy is given a
target pose to walk to. Since the table often lies between the robot and the target, the policy follows the shortest
path around the table and always heads for a point 0.8\,m ahead on that path, as in pure
pursuit~\cite{coulter1992purepursuit}. The velocity command slows down as the robot nears the target. The actor
observes its proprioceptive state, the lookahead point, the target heading, the velocity command and a gait phase
over five frames.

\noindent\textbf{Reward.} The main terms reward reaching the target pose. With $d$ the remaining distance along the route
and $\varepsilon$ the heading error, the arrival reward is
\begin{equation}
r_\text{arr}=\sum_{k=1}^{3}w_k\,\kappa_k\Big(\frac{d}{\sigma_k}\Big)
+\mathds{1}[d<0.5\,\text{m}]\sum_{k=1}^{4}w'_k\,\kappa_k\Big(\frac{\varepsilon}{\sigma'_k}\Big),
\label{eq:walk}
\end{equation}
where $\kappa_1(x)=1/(1+x^2)$, $\kappa_k(x)=1-\tanh|x|$ for $k>1$, $\sigma_1>\sigma_2>\sigma_3$ and
$\sigma'_1>\dots>\sigma'_4$. The indicator $\mathds{1}[\cdot]$ is 1 when its condition holds and 0 otherwise, so the
heading terms count only within 0.5\,m of the target. The first distance term decays slowly and guides the robot from
across the table. Unlike a Gaussian, a tanh kernel keeps a slope of $1/\sigma$ down to zero error, so the terms with
the smallest $\sigma$ still reward the last millimetre and the last tenth of a degree, well inside the arrival check.
Close to the target, the policy is also rewarded for standing still in its nominal posture. We keep these standing
terms positive, because as penalties they made standing near the target cost more than staying away from it. The
other terms are standard velocity-tracking, gait and smoothness terms~\cite{unitreerllab}, together with penalties for
coming too close to the table. Supplementary \cref{tab:s-walk-reward} lists all terms, widths and weights. An episode
ends when the robot falls or when a body other than the feet makes contact.

\noindent\textbf{Curriculum.} We train the walking policy in stages, each warm-started from the best checkpoint of the
previous one. Starting from walking to a target pose, the stages add the route around the table, then targets all
around the table, and finally more targets close to the rails. Each stage begins with 50 iterations that train only
the critic, so that the actor is not updated through a value function that has not yet learned the new reward terms.
Within a stage, 55\% of the episodes start at a random position 0.6 to 2.0\,m from the table with a random
heading, which covers the states in which a stroke can leave the robot during a game. The other episodes start far
from the target, near it or already at it, in 20\%, 15\% and 10\% of the episodes, so that every batch contains the
final approach and standing still. Episodes last 25\,s. We randomize friction, torso mass and PD gains, and push the robot every 4--6\,s.

\subsubsection{Striking Policy}
\label{sec:striker}
The striking policy receives a shot as the launch azimuth $\psi$ and speed $v$ of the cue ball, together with the cue ball's position relative to the pelvis, and plays one stroke.

\noindent\textbf{Scripted stroke.}
For each shot, a script produces chain targets along a fixed timeline. The robot brings the cue above the ball,
lowers it behind the ball and aims, draws it back, strikes and follows through, and then returns to its standing
posture. The whole stroke takes about 6.7\,s. The cue is tilted upward so that it passes over the rail, and tilted
further when it crosses the rail at an angle. We call this rail-aware elevation. The forward stroke follows a
minimum-jerk profile~\cite{flash1985coordination}, and the cue tip is fastest at contact, at the speed that sends the
cue ball off at the commanded speed $v$. While the cue is near the ball, the joint targets come from damped
least-squares inverse kinematics of the cue tip and axis. The script also sends joint velocity targets and
feed-forward torques that compensate for gravity and inertia. Before a shot is played, a kinematic check runs the
script through its key poses. The shot passes if the inverse kinematics converges, the cue stays clear of the table,
the balls and the robot's body, and the joints do not need to move faster than a set limit at contact. The planner
only proposes shots that pass this check.

\noindent\textbf{Residual actions.}
The scripted stroke alone is not precise enough. The PD controllers lag behind their targets, the pelvis moves under
the reaction of the arm, and a small error in the cue's direction at contact sends the ball noticeably off line. The
policy therefore adds a small residual to the chain targets of the script, and another to the leg targets of a frozen
walking policy that keeps the robot standing in place. The actor observes the robot's recent motion, the tracking
errors of the joints and the cue, the cue ball relative to the cue tip, the timing of the stroke and the command.

\noindent\textbf{Reward.} The reward has four parts, listed in supplementary \cref{tab:s-reward}. While the cue is near the ball, tracking terms reward keeping the cue tip at its scripted position and the cue pointing in its scripted direction. During the approach and the return, they reward following the scripted joint angles of the chain. Where the script is already right, they keep the residual small, so the stroke stays close to one that
passed the kinematic check. The launch reward is given once, when the cue ball leaves the cue:
\begin{equation}
r_\text{launch}=\sum_{i=1}^{3}a_i\,e^{-e_\psi^2/\sigma_{\psi,i}^2}+\sum_{i=1}^{3}b_i\,e^{-e_v^2/\sigma_{v,i}^2},
\label{eq:launch}
\end{equation}
where $e_\psi$ and $e_v$ are the azimuth and speed errors of the launch, $a_i$ and $b_i$ are weights,
$\sigma_{\psi,1}>\sigma_{\psi,2}>\sigma_{\psi,3}$ and $\sigma_{v,1}>\sigma_{v,2}>\sigma_{v,3}$. As in the arrival
reward of the walking policy, the widest kernel still changes when the azimuth error is several degrees, and the
narrowest keeps rising as the error shrinks to a fraction of a degree. This reward scores the launch itself, so the
policy is free to move away from the script wherever that gives a better launch. Double hits, moving the ball before
contact and missing it are penalized. Body terms penalize foot slip, pelvis motion and unwanted contacts, and keep the actions smooth. A final
bonus rewards ending in a posture from which the walking policy can take over. An episode ends when the robot falls or
makes an unwanted contact.

\noindent\textbf{Start states and curriculum.}
Each episode is one stroke. It starts from a state recorded at the end of a real walk of the walking policy, so the
striking policy trains on the arrival errors, postures and leg states that it will meet in play. From each start state, we only use shots that pass the kinematic check, since the planner only sends such shots in play.
All environments start training at the same moment, so their strokes would stay in step. We therefore delay the
stroke in each environment's first episode by a random time of up to a few seconds, so that each PPO batch covers all
phases of the stroke. Three curriculum levels gradually widen the range of cue-ball positions relative to the pelvis, launch azimuths and launch speeds, up to $\pm10\dg$ and
0.2--0.8\,m/s at the top level. Three quarters of the environments train at the current level and the rest at an
easier one, so that the policy keeps what it learned earlier. The policy moves to the next level once half of its
recent episodes at the current level hit the ball within 1\dg{} and 0.05\,m/s of the command.

\noindent\textbf{Two-stage training.} We train with 4096 environments for 3000 iterations per stage. The first stage is
meant to explore from a stroke that already reaches the ball. It begins at the easiest level, with the last layer of
the actor initialized to zero, so the untrained policy adds no residual and plays the scripted stroke exactly. The
policy reached the top level within 250 iterations. By the end of this stage, most of the remaining error in the
launch direction came from the cue tip moving sideways at contact. The second stage therefore begins at the top level
from the best first-stage checkpoint and adds a reward for a tip that moves straight along the shot line when it meets
the ball. It also makes small changes to the scripted stroke and the table model, listed in the supplementary
material. We deploy the second-stage policy at iteration 2500.

\noindent\textbf{Switching between the policies.}
\label{sec:handover}
When the striking policy takes over, it controls the waist and the right arm and adds a small residual to the legs, which stay under the frozen
walking policy, now commanded to hold the robot where it stopped. This is the same leg controller the striker was
trained with. The only setting that changes on the robot is the gains of the waist roll and pitch joints, which switch
from the walking policy's values to the striker's. The striker acts deterministically on noise-free observations.
Because the walking policy keeps running through the stroke, its observation history is up to date when it takes back
control, so neither policy sees a sudden change in its inputs.

\section{Experiments}
\label{sec:experiments}
We test each policy on its own, then let the full system play complete games, remove parts of the planner one at a
time, and trace where the remaining games are lost.

\subsection{Experimental Setup}
\label{sec:setup}
\paragraph{Games.} Each game starts from a random layout. The cue ball and the eight object balls are placed uniformly
on the cloth, at least 5\,mm apart and from the cushions and pockets, and the robot starts 0.6--2.0\,m from the
table's outer rails with a random heading. We simplify the rules of 8-ball. There is no break shot, and the object
balls may be potted in any order. A scratch ends the game, since the robot cannot place the cue
ball by hand; other fouls do not. We developed the system on layouts 0--511, the development layouts, and report all game results on layouts
512--1023, the held-out layouts, on which no model was trained and no parameter was tuned.

\noindent\textbf{Metrics.} A game is cleared when the robot pots all eight object balls without potting the cue ball. We
report the clear rate, the share of games cleared. In each ablation, we remove or change one part of PoolBot and let
both versions play the same 512 layouts with the same trained policies. We report the change in clear rate with a
95\% interval obtained by resampling the layouts (supplementary \cref{sec:s-stats}).

\noindent\textbf{Policy evaluation.} We test the striking policy on 4096 start states that were not used in training. Each
pairs a robot pose recorded at the end of a walk with a shot from the full training range, and the policy plays one
stroke from each, without exploration noise and with exact observations from the simulator. A hit is valid if the cue
touches the cue ball once without staying on it, and the cue's centre line passes within 9\,mm of the ball's centre.
For valid hits, $e_\psi$ and $e_v$ are the errors in launch direction and speed against the command. We test the
walking policy in the same way on 4096 walks.

\subsection{Striking Policy}
\label{sec:exp-striker}

\begin{table}[t]
\caption{\textbf{Striking policy} on the 4096 test start states, averaged over three evaluations at iterations
2.8--3k of stage~1 and 2.4--2.6k of stage~2. Valid: one clean hit within 9\,mm of the ball centre. $\le$1\dg: valid
hits with $|e_\psi|\le1\dg$ and $|e_v|\le0.05$\,m/s whose episode did not end early. Errors are over valid hits.
Ended: episodes ended early by a fall or an unwanted contact. Upper body: residual on the waist and arm joints;
+legs: also on the leg joints. $^\dagger$Deployed.}
\label{tab:striker}
\centering
\footnotesize
\setlength{\tabcolsep}{2.4pt}
\begin{tabular}{@{}llcccccc@{}}
\toprule
 \multirow{2}{*}{Policy} & \multirow{2}{*}{Iter.} & Valid & $\le$1\dg & \multicolumn{2}{c}{$|e_\psi|$ (\dg)} & $|e_v|$ & Ended \\
\cmidrule(lr){5-6}
 & & (\%) & (\%) & med. & p90 & (mm/s) & (\%) \\
\midrule
Scripted only & 0 & 11.0 & 1.5 & 1.27 & 3.58 & 20.5 & 70.75 \\
\midrule
Stage 1, upper body & 3k & 98.3 & 95.5 & 0.11 & 0.33 & 4.3 & 0.37 \\
Stage 1, +legs & 3k & 98.0 & 95.1 & 0.12 & 0.39 & 5.6 & 0.24 \\
Stage 2, upper body & +2.5k & 97.8 & 96.1 & 0.11 & 0.31 & 4.1 & 0.12 \\
Stage 2, +legs$^\dagger$ & +2.5k & \textbf{98.5} & \textbf{96.6} & \textbf{0.10} & \textbf{0.31} & 5.2 &
\textbf{0.11} \\
\bottomrule
\end{tabular}
\vspace{-0.3cm}
\end{table}

\noindent\textbf{Precision.} The scripted stroke alone produces a valid hit in only 11.0\% of strokes (\cref{tab:striker}),
and 70.8\% of its episodes end early, mostly because the cue touches something other than the cue ball. The first stage ends with
98\% valid hits and median errors of 0.11--0.12\dg{} and 4--6\,mm/s. The second stage removes most of the
remaining failures and cuts early endings from 0.24--0.37\% to 0.11--0.12\%. The leg residual does not change the precision.
Slow strokes are less precise in direction, with a median error of 0.20\dg{} at 0.2--0.3\,m/s against 0.08\dg{}
at 0.7--0.8\,m/s, while the median speed error stays at 4--6\,mm/s in every speed range (supplementary \cref{fig:speed}).
This precision carries over to
complete games: of the 3438 pot attempts on the held-out layouts, 97.1\% were valid hits, with median errors of
0.12\dg{} and 5.5\,mm/s.

\subsection{Training Design of the Striking Policy}
\label{sec:exp-design}

\begin{table}[t]
\caption{\textbf{Training design of the striking policy.} Each version is trained from scratch in one stage. Values
average the last three evaluations (iterations 3.8--4k) over seeds, with the range over seeds in brackets.
$\le$0.5\dg: valid hits within 0.5\dg{} and 0.03\,m/s whose episode did not end early. Top level: seeds that reached
the widest range of shots, and when. Other columns as in \cref{tab:striker}.}
\label{tab:design}
\centering
\footnotesize
\setlength{\tabcolsep}{1.8pt}
\begin{tabular}{@{}lccccc@{}}
\toprule
 & Valid & $\le$1\dg & $\le$0.5\dg & Ended & Top \\
Version (seeds) & (\%) & (\%) & (\%) & (\%) & level \\
\midrule
Ours (4) & 98.1 & 96.5 & \textbf{94.0} {\scriptsize[93.3, 95.0]} & 0.13 & 4/4, 0.25k \\
\midrule
w/o feed-forward (4) & 72.7 & 54.3 & 37.9 {\scriptsize[0, 54.4]} & 14.6 & 3/4, 2.25--2.5k \\
w/o scripted stroke (2) & 0 & 0 & 0 & 5.6 & 0/2 \\
\midrule
w/o launch reward (2) & 99.3 & 44.9 & 1.5 {\scriptsize[1.3, 1.7]} & 0.07 & 2/2, 1.1--1.8k \\
Widest terms only (2) & 98.6 & 96.7 & 84.0 {\scriptsize[81.9, 86.1]} & 0.04 & 2/2, 0.3k \\
\bottomrule
\end{tabular}
\vspace{-0.6cm}
\end{table}

\begin{figure}[t]
\centering
\includegraphics[width=\columnwidth]{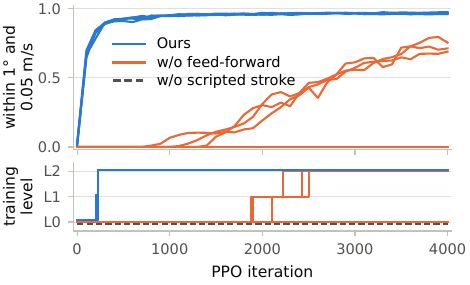}
\caption{\textbf{Learning curves of the training-design versions}, one line per seed. Top: held-out strokes that are
valid hits within 1\dg{} and 0.05\,m/s without termination (evaluated every 100 iterations). Bottom: curriculum level
during training, slightly offset per version.}
\label{fig:design}
\vspace{-0.6cm}
\end{figure}

\noindent\textbf{Setup.} We retrain the striking policy from scratch in one stage with the stage-2 task and change one thing
at a time. Each run starts at the easiest of the three curriculum levels of \cref{sec:striker}, and moves up a level
once half of its last 2048 episodes at the current level launch the cue ball within 1\dg{} and 0.05\,m/s of the
command. The top level covers the full range of shots, up to $\pm10\dg$ and 0.2--0.8\,m/s. Without feed-forward, the script sends only its joint position
targets. Without the scripted stroke, the reward and observations stay the same, but the script sends no targets: the
policy's output is added to the standing posture to give the waist and arm targets, scaled ten times larger than our
residual so that it can reach every pose of the scripted stroke. Without
launch reward, \cref{eq:launch} is dropped. With the widest terms only, each launch error keeps only its widest term
in \cref{eq:launch}, weighted by the sum of all three, so that a perfect launch earns the same reward.

\noindent\textbf{The scripted stroke makes the launch reward reachable.} With our recipe, all four seeds reach the top level
within 250 iterations and end as precise as the deployed two-stage policy (\cref{tab:design,fig:design}). Without the scripted stroke, the policy never exceeds 0.2\% valid hits. After its first swings into
the table, it holds the cue tip a median of 24\,cm behind the ball. The launch reward is paid only at contact, so this
policy never receives it, while keeping still avoids every penalty. The feed-forward torques then keep the stroke
where that reward is paid. Without them, the arm sags under gravity, and after 500 iterations 99.5\% of the strokes
still end with the cue on the table. Three of four seeds learn to compensate, but reach the top level about ten times
later and end far less precise, with 6--15\% of episodes ending early and launches 0.03--0.05\,m/s too slow at
0.7--0.8\,m/s. The fourth never leaves the easiest level.

\noindent\textbf{The launch reward moves the stroke off the script.} Without it, the tracking terms still teach a clean
stroke with 99.3\% valid hits, but the policy keeps the script's own bias, launching 0.65--0.68\dg{} to the robot's
right and 3--7\,cm/s too slow on average, so only 1.5\% of its strokes land within 0.5\dg{} and 0.03\,m/s. The narrow
terms supply the last fraction of a degree. With the widest terms only, the policy is as good within 1\dg{} and
0.05\,m/s (96.7\% against 96.5\%), but a mean bias of 0.17--0.22\dg{} remains, and 9--12 points fewer strokes land
within 0.5\dg{} and 0.03\,m/s than with our reward on the same seeds.

\subsection{Walking Policy}
\label{sec:exp-walker}
\noindent\textbf{Arrival.} The walking policy arrives within 2\,cm and 2\dg{} in 99.68\% of the 4096 test walks, with median
final errors of 1.1\,mm and 0.08\dg. In the held-out games, 8439 of the 8445 walks arrived within the time limit, and
99\% of the walks stopped within 3.0\,mm and 0.42\dg{} of the target. The narrow tanh terms of \cref{eq:walk} make
this possible (\cref{tab:walk-reward}). With only the widest distance and heading terms, the robot stops several
centimetres short and almost never passes the arrival check. With a Gaussian in place of the tanh, it still arrives,
but its median position error nearly doubles.
\begin{table}[t]
\caption{\textbf{Arrival reward of the walking policy.} The first stage of the walking policy is retrained with the
same seed and only \cref{eq:walk} changed, and evaluated at iterations 2.5k, 2.75k and 3k. Arrived: episodes that
pass the arrival check. Position and heading: median final errors.}
\label{tab:walk-reward}
\centering
\footnotesize
\setlength{\tabcolsep}{4pt}
\begin{tabular}{@{}lccc@{}}
\toprule
 & Arrived & Position & Heading \\
Reward & (\%) & (mm) & (\dg) \\
\midrule
Ours & 99.7 & \textbf{1.11} & \textbf{0.107} \\
Widest terms only & 0.04 & 25.1 & 5.66 \\
Gaussian narrow terms & \textbf{99.8} & 2.00 & 0.147 \\
\bottomrule
\end{tabular}
\vspace{-0.3cm}
\end{table}

\subsection{Full Games}
\label{sec:exp-racks}

\begin{table}[t]
\caption{\textbf{Full games} on the 512 held-out layouts. Cleared: share of games cleared. Scratch: games that ended
with the cue ball pocketed or off the table. $\Delta$: clear rate minus that of PoolBot on the same layouts, with 95\%
interval. Bottom: the planner plays without the robot; each planned launch is set on the cue ball directly.}
\label{tab:racks}
\centering
\footnotesize
\setlength{\tabcolsep}{4pt}
\begin{tabular}{@{}lccc@{}}
\toprule
Method & Cleared (\%) & Scratch & $\Delta$ (points) \\
\midrule
PoolBot (full) & 79.1 & 99 & -- \\
\midrule
w/o kinematic check & 55.7 & 79 & $-23.4$ {\scriptsize[$-28.7$, $-18.0$]} \\
w/o 4\,cm clearance$^a$ & 64.8 & 161 & $-14.3$ {\scriptsize[$-19.7$, $-8.8$]} \\
w/o rail-aware elev. & 67.2 & 140 & $-11.9$ {\scriptsize[$-17.4$, $-6.6$]} \\
Scored w/o errors & 78.7 & 97 & $-0.4$ {\scriptsize[$-5.5$, 4.5]} \\
\midrule
Ideal launch & 93.2 & 26 & $+14.1$ {\scriptsize[10.0, 18.2]} \\
\quad + robot's errors$^b$ & 92.6 & 31 & $+13.5$ {\scriptsize[9.4, 17.8]} \\
\quad + assumed errors & 79.3 & 87 & $+0.2$ {\scriptsize[$-4.7$, 5.1]} \\
\bottomrule
\end{tabular}\\[2pt]
{\raggedright\scriptsize $^a$Added after the first results of the other removals. $^b$Except strokes played into a
nearby cushion.\par}
\vspace{-0.6cm}
\end{table}

\noindent\textbf{Main results.} PoolBot clears 405 of the 512 held-out games (79.1\%) and pots 7.42 of the eight object
balls per game on average (\cref{tab:racks}). A cleared game takes a median of 15 strikes and 179\,s of simulated time,
with a walk before every strike. Of the 3438 pot attempts, 90.8\% potted the called ball without a scratch, and only three games ended in a fall. Of the 107 games it does not clear, 99 end in a scratch, none after three
replans in a row, and the other eight with no playable shot, at a limit or in a fall. \cref{fig:teaser} shows one cleared game.

\noindent\textbf{Planner components.} Running the kinematic check during planning matters most. Without it, the shot is
still checked once the robot arrives, but the planner now sends the robot to shots it cannot play: the check after
arrival rejects 23.9\% of shots instead of 8.1\%, 134 games end after three replans in a row, and 120 fewer games are
cleared. The two rules that keep the cue clear of the rails come next. When a pot no longer has to leave the cue ball 4\,cm
from every cushion, the cue ball more often stops against a cushion, where many strokes cannot pass over the rail,
and 73 fewer games are cleared. Without rail-aware elevation (\cref{sec:striker}), the check rejects strokes that cross a nearby rail at an angle, so
the robot more often has to play the cue ball into a cushion less than 8\,cm away, 262 times instead of 177, and 61
fewer games are cleared.

Scoring under launch errors leaves the clear rate unchanged and makes the robot's pots more reliable. When each
candidate is scored by a single simulation of its planned launch, with no error added, the planner clears 78.7\% of
the games but picks harder pots: 82.0\% of its 3686 pot attempts go in without a scratch, against 90.8\% of 3438 for
PoolBot. Since a missed ball is simply played again, this costs strikes rather than games, and a cleared game takes a
median of 17 strikes instead of 15 (supplementary \cref{tab:s-ends}).

\subsection{Where Games Are Lost}
\label{sec:exp-exec}
To separate execution from planning, we replay the held-out layouts with the same planner but without the robot,
setting each planned launch directly on the cue ball (\cref{tab:racks}, bottom). With these ideal launches, the
planner clears 93.2\% of the games, 14.1 points more than with the robot. The robot's launch errors explain little of
this gap. We recorded the direction and speed errors of 7511 strokes that the robot played on 512 other layouts and
added one of them, drawn at random, to each ideal launch. The clear rate drops only to 92.6\%, three games fewer: more
pots miss, but with no opponent, a missed ball is simply played again.

\begin{figure}[t]
\centering
\includegraphics[width=\columnwidth]{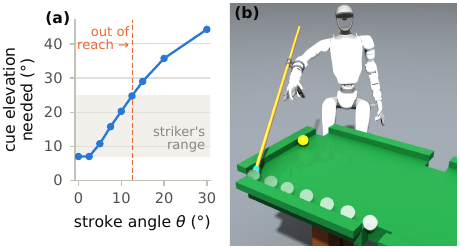}
\caption{\textbf{Strokes from a cue ball resting against a cushion.} (a) The cue elevation that keeps the cue 15\,mm
above the rail, as a function of the angle $\theta$ between the stroke and the cushion. (b) The last stroke of a
held-out game. The robot strikes the cue ball into the cushion at 60\dg, and the cue ball runs along the cushion into
the middle pocket. The robot is shown at contact and the cue ball every 10\,cm along its path.}
\label{fig:cushion}
\end{figure}

Strokes that play the cue ball into a nearby cushion end 56 of the 107 games that PoolBot does not clear. Usually the
cue ball rests against that cushion, and a stroke away from it has to rise steeply to clear the rail. It needs about
11\dg{} of elevation at 5\dg{} off the cushion line and 20\dg{} at 10\dg, and beyond 12.5\dg{} it needs more than the
striker's maximum of 25\dg{} (\cref{fig:cushion}a). Most strokes from such a cue ball are therefore played into the
cushion. The planner expects the cue ball to rebound, but the cue pins the ball against the cushion and the ball leaves
along it, often into the next pocket (\cref{fig:cushion}b). The robot loses the cue ball on 31\% of these strokes and
on 0.6\% of all others. The error replay misses these losses because it sets each launch directly on the cue ball, which
then rebounds off the cushion. The planner's assumed errors give a similar clear rate, 79.3\%, only because they are
pessimistic on ordinary shots: 79.8\% of called balls drop under them, against 91\% for the robot.

\section{Limitations and Future Work}
\label{sec:limits}
Several limitations remain. First, all
results are in simulation, and the planner reads the ball positions from the simulator; a real G1 will need to
perceive the balls and its own pose, and the striker must keep its precision on real hardware. Second, the cue is mounted on the forearm rather than held with a hand and a
bridge, and the robot hits only the centre of the cue ball. Third, our game relaxes the rules of 8-ball: there is no break shot, balls may be potted in any order, and cue-ball-only strokes are allowed as a last resort. Finally, about half of the uncleared games end on a cue ball frozen against a cushion; training the striker on such states, and using the planner's simulations to propose strokes rather than only to rank them, are natural next steps.

\section{Conclusion}
\label{sec:conclusion}
We presented PoolBot, to our knowledge the first system with which a humanoid robot plays complete games of pool,
walking to every shot and striking with its whole body. Its parts are built around one requirement, that every
planned shot be one the robot can actually play. The planner chooses the stance and the shot together, keeps only
strokes that pass the kinematic check, and scores them under launch errors larger than the robot's. The walking
policy stops within millimetres of its target, and the residual striking policy launches the cue ball with median
errors of 0.10\dg{} and 5\,mm/s over 0.2--0.8\,m/s. A simulated Unitree G1 clears 79.1\% of 512 held-out games with
no reset between shots. We expect the same approach, a planner that reasons about what the body can execute together
with a residual policy on a scripted motion, to carry over to other tasks in which a humanoid walks to a spot and
then uses a tool with precision.

\section*{LLM Usage Statement}
We used Claude Code to help write the code for our experiments, run and analyze them, and to draft and edit parts of the manuscript. The authors directed the work, checked the results and the
text, and take full responsibility for the content of this paper.

{
    \small
    \bibliographystyle{ieeenat_fullname}
    \bibliography{main}
}

\clearpage
\setcounter{page}{1}
\maketitlesupplementary
\setcounter{section}{0}
\renewcommand{\thesection}{\Alph{section}}
\setcounter{table}{0}
\renewcommand{\thetable}{S\arabic{table}}
\setcounter{figure}{0}
\renewcommand{\thefigure}{S\arabic{figure}}

This supplementary material follows the order of the main paper. \cref{sec:s-sim} describes the simulation.
\cref{sec:s-method} gives further details of the methodology in \cref{sec:method}: the shot planner
(\cref{sec:s-planner}), the walking policy and striking after an imprecise arrival (\cref{sec:s-walker}), and the
striking policy (\cref{sec:s-striker}). \cref{sec:s-exp} gives further details of the experiments in
\cref{sec:experiments}: the training-design ablation of the striking policy (\cref{sec:s-design}), the full games
(\cref{sec:s-racks}), and our statistical protocol (\cref{sec:s-stats}).

\section{Simulation}
\label{sec:s-sim}
\noindent\textbf{Software and hardware.} We use Isaac Lab 2.1.1 on Isaac Sim 4.5, with GPU PhysX stepping at 200\,Hz and
four physics steps per control step, and train with rsl\_rl 2.3.3. Each policy trains on a single NVIDIA RTX 4090 or
RTX 5090 GPU, and each evaluation job plays 128 games in parallel on one GPU.

\noindent\textbf{Robot and cue.} The PD gains (stiffness in N\,m/rad, damping in N\,m\,s/rad) are 200/5 for the waist, 40/10
for the arm joints, and 100/2, 150/4 and 40/2 for the hip, knee and ankle joints. While walking, the waist roll and
pitch joints use the walking policy's gains (stiffness 40, effort limit 25\,N\,m); when the striking policy takes over they switch
to the striker's (200 and 50\,N\,m). The cue is a separate rigid body of 0.55\,kg, attached by a fixed joint to the right
forearm, to which we add 0.12\,kg for the mount. Collisions between the robot's own links are disabled; the cue
collides with the table, the balls and every robot link except the forearm that carries it.

\noindent\textbf{Balls.} All nine balls share one material: static and dynamic friction 0.035 and 0.02, restitution 0.92
and angular damping 0.02. Since PhysX has no rolling resistance, a rolling ball on the cloth is slowed at
0.0525\,m/s$^2$ by updating its velocity at every physics step. A ball is at rest when it is slower than 1\,cm/s for
0.5\,s.

\noindent\textbf{Repeatability.} PhysX runs with GPU dynamics and without enhanced determinism, so two runs of the same
layouts are not identical. In two development runs on layouts 0--383 whose planners made identical first decisions, the
ball states after the first strike agreed within 0.1\,mm in all 383 games in which both played it, yet in 370 games
the states diverged later while the decisions were still identical (at a median of the third decision). We therefore
treat the outcome of each game as random and compare versions with paired tests over many layouts (\cref{sec:s-stats}).

\section{Methodology Details}
\label{sec:s-method}
\subsection{Execution-Aware Shot Planner}
\label{sec:s-planner}
\cref{tab:s-planner} lists the planner's parameters. We set the azimuth spread and the edge-hit rate of the error
model from the launches of an earlier version of the striker (9--10\% edge hits) and kept them for the final striker,
whose errors are several times smaller, so that the planner keeps a margin. Every candidate, including safety shots, is checked with the striker's kinematic check before it is
scored.

\begin{table}[t]
\caption{\textbf{Planner parameters.}}
\label{tab:s-planner}
\centering
\footnotesize
\setlength{\tabcolsep}{1pt}
\begin{tabular}{@{}lr@{}}
\toprule
Parameter & Value \\
\midrule
\multicolumn{2}{@{}l}{\emph{Ball model}} \\
Sliding / rolling deceleration & 0.197 / 0.0525\,m/s$^2$ \\
Ball--ball restitution & 0.93 \\
Cue ball after a hit rolls at & $\tfrac57$ new velocity $+\tfrac27$ spin \\
Cushion: normal / tangential factor & $0.536-0.156\kappa$ / 0.93 \\
\midrule
\multicolumn{2}{@{}l}{\emph{Candidates}} \\
Maximum cut angle & 75\dg \\
Max.\ elevation (\cref{eq:elev}), margin $m$ & 15\dg, 1\,cm \\
Cue ball ahead / right of pelvis (m) & 1.04--1.22 / 0.14--0.35 \\
Launch direction about the heading & $\pm8\dg$ \\
Base targets checked per shot & up to 6 \\
Pot speeds & 0.3, 0.4, 0.5\,m/s \\
Safety-shot speeds & $\le$0.5\,m/s \\
\midrule
\multicolumn{2}{@{}l}{\emph{Scoring}} \\
Azimuth noise $\sigma_\text{az}$ & 0.6\dg \\
Edge hits $p_\text{edge}$, deflection & 0.09, $\mathcal{U}(5\dg,12\dg)$ \\
Speed noise & 0.02\,m/s \\
MC shots, draws, re-scoring draws & 6, 64, 128 \\
Cue ball left inside cushions by & 4\,cm \\
\midrule
\multicolumn{2}{@{}l}{\emph{Safety shots}} \\
Minimum success rate & 0.75 \\
Defer a pot below / at most in a row & 0.4 / 2 \\
\bottomrule
\end{tabular}
\end{table}

\subsection{Walking Policy}
\label{sec:s-walker}
\begin{table*}[t]
\caption{\textbf{Rewards of the walking policy.} Cauchy: $1/(1+(e/\sigma)^2)$; tanh: $1-\tanh(|e|/\sigma)$; see
\cref{sec:walker} for why both are used. $d$: remaining route distance; $\varepsilon$: heading error; $e_\text{feet}$:
mean planar distance of the feet from the nominal stance; $c$: pelvis clearance to the outer rails; $d_\text{cue}$:
distance from the cue to the table. Dense terms are multiplied by the control period (0.02\,s); the termination penalty
is paid once.}
\label{tab:s-walk-reward}
\centering
\footnotesize
\setlength{\tabcolsep}{6pt}
\begin{tabular}{@{}lllr@{}}
\toprule
Term & Error or condition & $\sigma_i$ & $w_i$ \\
\midrule
Position & $d$; Cauchy, tanh, tanh & 0.5, 0.1, 0.02\,m & 1, 1, 1.5 \\
Heading & $\varepsilon$ if $d<0.5$\,m; Cauchy, tanh, tanh, tanh & 0.5, 0.2, 0.03, 0.005\,rad & 1, .5, 1, 1 \\
Foot placement & $e_\text{feet}$ if $d<0.2$\,m; tanh & 0.03\,m & 1 \\
Feet down$^\ast$ & fraction of feet in contact & & 0.5 \\
Standing still$^\ast$ & $\exp(-(v_{xy}/\sigma_1)^2-(\omega_z/\sigma_2)^2)$ & 0.1\,m/s, 0.3\,rad/s & 0.5 \\
Standing pose$^\ast$ & $\exp(-\sum|q-q_\text{nom}|/\sigma)$ & 1\,rad & 0.5 \\
Velocity tracking & $\exp(-\lVert v_{xy}-v_{xy}^\text{cmd}\rVert^2/\sigma^2)$ & 0.5\,m/s & 1 \\
Yaw-rate tracking & $\exp(-(\omega_z-\omega_z^\text{cmd})^2/\sigma^2)$ & 0.5\,rad/s & 0.5 \\
Gait & feet matching a 0.8\,s two-phase clock (command $>0.1$) & & 0.5 \\
Foot clearance & $\exp(-\sum_\text{feet}(z-0.1\,\text{m})^2\tanh(2\lVert v_{xy}\rVert)/0.05)$ & & 1 \\
Alive & not terminated & & 0.15 \\
\midrule
Table keep-out & $((0.2\,\text{m}-c)_+/0.2\,\text{m})^2$ & & $-5$ \\
Overspeed & $(\lVert v_{xy}\rVert-1.2\,\text{m/s})_+^2$ & & $-4$ \\
Cue margin & $\min((0.02\,\text{m}-d_\text{cue})_+/0.02\,\text{m},\,1)$ & & $-2$ \\
Termination & fall, non-foot contact $>$10\,N, or cue slip in the hand & & $-5$ \\
\midrule
Vertical velocity & $v_z^2$ & & $-2$ \\
Roll and pitch rate & $\lVert\omega_{xy}\rVert^2$ & & $-0.05$ \\
Tilt & $\lVert g_{xy}\rVert^2$ (gravity in the pelvis frame) & & $-5$ \\
Pelvis height & $(z-0.78\,\text{m})^2$ & & $-10$ \\
Joint velocity & $\lVert\dot q\rVert^2$ & & $-10^{-3}$ \\
Joint acceleration & $\lVert\ddot q\rVert^2$ & & $-2.5\times10^{-7}$ \\
Action rate & $\lVert a_t-a_{t-1}\rVert^2$ & & $-0.05$ \\
Joint limits & distance beyond the soft limits & & $-5$ \\
Energy & $\sum|\tau\dot q|$ & & $-2\times10^{-5}$ \\
Waist, hip roll, hip yaw & $\sum|q-q_\text{nom}|$ & & $-1$, $-1$, $-0.5$ \\
Foot slip & $\sum_\text{feet}\lVert v_{xy}\rVert$ in contact & & $-0.2$ \\
Other contacts & bodies other than the feet above 1\,N & & $-1$ \\
\bottomrule
\end{tabular}\\[2pt]
{\raggedright\scriptsize $^\ast$Paid only in the arrive zone, within 10\,cm and 0.15\,rad of the target.\par}
\end{table*}

\noindent\textbf{Commands and observations.} The policy outputs position targets for the 12 leg and 3 waist joints, at
0.25\,rad per unit action around the nominal pose. The far-field velocity law has a gain of 0.8 and limits of
0.6\,m/s and 0.8\,rad/s; the near-field law limits the command to 0.4\,m/s forward, 0.3\,m/s sideways and
0.6\,rad/s, and the two are blended between 0.7 and 0.3\,m from the target. The actor observes five stacked frames
(455 dimensions; the carrot is clipped to 2.5\,m). The critic additionally receives the root height, foot contacts and
placement, and the distance, heading error, route length and table clearance (104 dimensions).

\noindent\textbf{Rewards, starts and randomization.} \Cref{tab:s-walk-reward} lists the reward terms. Episodes
start holding at the target (within 3\,cm and 3\dg; probability 0.10), near it (3--50\,cm; 0.15), far from it
(0.5--2.0\,m; 0.20), or on a ring 0.6--2.0\,m from the table with a random heading (0.55). Targets are base targets
for random cue-ball positions 0.15--0.5\,m from a cushion. We randomize friction (0.3--1.0), torso mass ($-1$ to
$+3$\,kg) and PD gains ($\pm10\%$), push the robot with velocity changes of 0.5\,m/s every 4--6\,s, and add
observation noise.

\noindent\textbf{Training.} We use 4096 environments, a discount of 0.99, an entropy coefficient of 0.01 and an initial
action noise of 1.0. The policy was trained in four consecutive runs, each warm-started from the previous one, for
5250 iterations in total; the frozen walking policy that the striker uses as its leg base is the checkpoint after
4000 of these iterations. We evaluate checkpoints on 4096 walks without exploration noise, pushes or observation
noise, and deploy the best of nine evaluated checkpoints of the last run; at the neighbouring checkpoints, the arrival rates
were 99.46\% and 99.15\%, against 99.68\% for the deployed checkpoint.

\begin{figure}[t]
\centering
\includegraphics[width=\columnwidth]{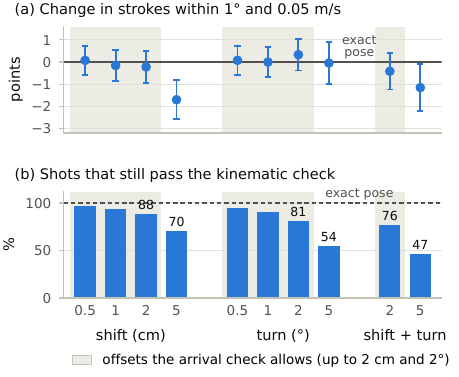}
\caption{\textbf{Striking after an imprecise arrival.} Before the stroke, the robot is shifted by 0.5--5\,cm, turned
by 0.5--5\dg, or both. (a)~Change in the share of the 4096 test strokes that land within 1\dg{} and 0.05\,m/s,
against the same strokes from the exact pose, with 95\% intervals. (b)~Share of shots that still pass the kinematic
check from the displaced pose; all of them pass from the exact pose.}
\label{fig:s-arrival}
\end{figure}

\noindent\textbf{Striking after an imprecise arrival.} Before the stroke, we shift the robot, turn it, or both, check the
shot again from the new pose, and replay the 4096 test strokes of the striking policy (\cref{fig:s-arrival}). The
arrival check lets the robot stop up to 2\,cm and 2\dg{} from its target. With both offsets at this limit, the share
of strokes within 1\dg{} and 0.05\,m/s falls by 0.4 points, and a turn of up to 5\dg{} never lowers it by more than
0.1 point. The 95\% intervals of all these changes include zero. Precision drops only when the robot is shifted by
5\,cm, by 1.7 points, or by 1.2 points with a 5\dg{} turn added, and 0.8\% of these strokes end in a fall. The
walking policy stops within 3\,mm and 0.42\dg{} in 99\% of its walks, well inside these offsets. A displaced robot
loses shots more than precision: at 2\,cm and 2\dg, a quarter of the shots fail the kinematic check, mostly because
the cue ball leaves the range the striker was trained on, and the planner chooses again.

\subsection{Striking Policy}
\label{sec:s-striker}
\noindent\textbf{Scripted stroke.} The timeline is: hold (0.2\,s); joint-space approach to a hover pose 5\,cm above the
address point (1.2\,s); lowering to the address point (0.6\,s); aiming (0.4\,s); backswing (0.5\,s); pause
(0.2\,s); forward stroke and follow-through; hold (0.3\,s); lift (0.3\,s); retreat along the line while rising to
10\,cm (0.4\,s); joint-space return to the standing posture (1.0\,s); and a still phase (0.8\,s). The elevation is
$e=\max(e_\text{min}+1\dg,\,7\dg)$, at most 25\dg, where $e_\text{min}$ keeps the bottom of the shaft 2\,cm above the
rail at the cushion face. With rail-aware elevation, $e$ is then raised in steps of 0.25\dg{} until the shaft's 3D
distance to the rail is at least 15.5\,mm. The forward stroke covers twice the backswing distance
$s_b=\max(0.24\,\text{s}\cdot v_c,\,0.06\,\text{m})$, where $v_c$ is the tip speed at contact, so that it lasts
$1.875\,s_b/v_c$; the follow-through is the decelerating half of a 0.25\,s profile. The inverse kinematics uses a
damping of $10^{-5}$ and a null-space gain of 0.1, and the feed-forward torque is capped at 60\% of each joint's
limit.

\noindent\textbf{Kinematic check.} At the key poses of the timeline, a shot passes when the inverse kinematics error is
below 0.2\,mm and 0.05\dg; the cue clears the rails by 1.5\,cm, the cloth by 1.2\,cm and the cue ball before contact by
1\,cm; the cue clears the torso and right upper arm by 2\,cm (cylinder approximations); the joint-space approach and
return clear the table by 1\,cm; and the joint speed needed at contact is at most 4\,rad/s.

\noindent\textbf{Actions and observations.} Actions are clipped to $\pm4$. The upper-body-only version leaves the legs to the
frozen walking policy. \cref{tab:s-obs} lists the observations: the actor receives the last three frames with noise
(333 dimensions with leg residuals, 297 without), and the critic the current noise-free frame and privileged terms
(125 and 113 dimensions).

\begin{table}[t]
\caption{\textbf{Observations of the striking policy} (per frame, with leg residuals).}
\label{tab:s-obs}
\centering
\footnotesize
\setlength{\tabcolsep}{4pt}
\begin{tabular}{@{}lccc@{}}
\toprule
Observation & Dim. & Actor & Critic \\
\midrule
Base linear and angular velocity & 6 & \checkmark & \checkmark \\
Projected gravity & 3 & \checkmark & \checkmark \\
Chain error $q-q^*$, $\dot q$, $\dot q^*$ & 21 & \checkmark & \checkmark \\
Chain reference offset $q^*-q_\text{home}$ & 7 & \checkmark & \checkmark \\
Leg error $q-q_\text{W}$ and leg velocity & 24 & \checkmark & \checkmark \\
Tip target error (yaw frame) & 3 & \checkmark & \checkmark \\
Cue axis $\times$ shot line & 3 & \checkmark & \checkmark \\
Line velocity $-$ tip velocity & 3 & \checkmark & \checkmark \\
Cue ball $-$ tip & 3 & \checkmark & \checkmark \\
Stroke phase (one-hot) & 13 & \checkmark & \checkmark \\
Time to contact, time to end & 2 & \checkmark & \checkmark \\
Commanded speed $v$ & 1 & \checkmark & \checkmark \\
Shot direction & 3 & \checkmark & \checkmark \\
Previous action & 19 & \checkmark & \checkmark \\
\midrule
Cue-ball velocity & 3 & -- & \checkmark \\
Launched and first-contact flags & 2 & -- & \checkmark \\
Foot slip, pelvis drift & 4 & -- & \checkmark \\
Pelvis height offset & 1 & -- & \checkmark \\
Foot contacts & 2 & -- & \checkmark \\
Curriculum level & 1 & -- & \checkmark \\
Tip height above the rail & 1 & -- & \checkmark \\
\midrule
Total per frame & & 111 & 125 \\
\bottomrule
\end{tabular}
\end{table}

\begin{table*}[t]
\caption{\textbf{Rewards of the striking policy.} Kernel terms pay $\sum_i w_i\exp(-e^2/\sigma_i^2)$; dense terms are
multiplied by the control period (0.02\,s). Launch terms are paid once and multiplied by 0.3 for an edge hit.}
\label{tab:s-reward}
\centering
\footnotesize
\setlength{\tabcolsep}{6pt}
\begin{tabular}{@{}lllr@{}}
\toprule
Term & Error or condition & $\sigma_i$ & $w_i$ \\
\midrule
Tip position & $\lVert p_\text{tip}-p^*\rVert$ (Cartesian phases) & 10, 3\,mm & 1, 1 \\
Cue axis & $\angle(a_\text{cue},a^*)$ (Cartesian phases) & 3, 1, 0.3\dg & .25, .5, .5 \\
Chain joints & $\lVert q-q^*\rVert$ (joint phases) & 0.05\,rad & 0.5 \\
Launch azimuth & $e_\psi$ & 3, 1, 0.25\dg & 3, 6, 6 \\
Launch speed & $e_v$ & .15, .05, .02\,m/s & 2, 3, 3 \\
Straight stroke$^\ddagger$ & tip sweep at contact & 2\dg & 3 \\
Still posture & $\lVert q-q_\text{start}\rVert$ (still phase) & 0.05\,rad & 1 \\
\midrule
Double hit or push & replaces the launch terms & & $-3$ \\
Ball disturbed & moved $>$2\,mm before contact & & $-5$ \\
Miss & no contact 0.3\,s after $t_c$ & & $-5$ \\
Termination & see text & & $-10$ \\
Exit & exit conditions hold at the end & & 3 \\
\midrule
Cue contact & cue force $>$1\,N (not the cue ball) & & $-2$ \\
Foot slip & $\sum_\text{feet}\min(v_\text{foot}/0.02\,\text{m/s}, 5)$ & & $-1$ \\
Foot in air & feet without contact & & $-2$ \\
Pelvis drift & $\min(d/0.02\,\text{m}, 5)$ & & $-1$ \\
Pelvis rotation & $\lVert\omega_\text{base}\rVert^2$ & & $-0.5$ \\
Still residual & $\lVert a_\text{chain}\rVert^2$ (still phase) & & $-1$ \\
Action rate & $\lVert a_t-a_{t-1}\rVert^2$ & & $-0.1$ \\
Action magnitude & $\lVert a\rVert^2$ & & $-0.05$ \\
Torque & $\sum\max(|\tau|/\tau_\text{max}-0.9,0)$ & & $-1$ \\
\bottomrule
\end{tabular}\\[2pt]
{\raggedright\scriptsize $^\ddagger$Stage 2 only.\par}
\end{table*}

\noindent\textbf{Rewards and terminations.} \cref{tab:s-reward} lists the reward terms. An edge hit is a contact at which
the cue's centre line passes more than 9\,mm from the ball centre. The exit bonus requires the chain to be within
0.05\,rad of its starting posture and slower than 0.2\,rad/s, the cue tip 2\,cm above the rail, the feet within 2\,cm
and the pelvis within 3\,cm of where they started, and the pelvis slower than 5\,cm/s. An episode terminates when the
pelvis drops below 0.55\,m, the uprightness falls below 0.65, the pelvis, torso or a knee receives more than 100\,N,
the cue's mount drifts by more than 2\,mm, or any body other than the feet receives more than 10\,N (for the cue,
excluding its contact with the cue ball).

\noindent\textbf{Curriculum and randomization.} At the top curriculum level, 12{,}178 of 24{,}402 sampled training shots
and 4{,}086 of 8{,}134 evaluation shots pass the kinematic check. A level is promoted when half of 2048 episodes are
valid hits within 1\dg{} and 0.05\,m/s without a termination. We randomize friction (0.3--1.0), torso mass ($-1$ to
$+3$\,kg) and leg PD gains ($\pm10\%$), add observation noise and do not push the robot. The episode clocks are
desynchronized by up to 4\,s at the first reset.

\noindent\textbf{Training.} Each stage runs 3000 iterations of 24 steps in 4096 environments, with a learning rate of
$3\times10^{-4}$ adapted to a KL target of 0.01, a discount of 0.995, GAE $\lambda=0.95$, clipping at 0.2, an entropy
coefficient of 0.002, 5 epochs of 4 mini-batches and an initial action noise of 0.3. A 25-iteration warm-up trains only
the critic (learning rate $10^{-3}$). With leg residuals, stage 1 took 6.9\,h on an RTX 4090 and stage 2 4.0\,h on an
RTX 5090, including evaluation jobs that shared the GPUs.

\noindent\textbf{Changes in stage 2.} Besides the straight-stroke reward, stage 2 changes three things. The lowest cue
elevation rises from 4\dg{} to 7\dg: in stage 1, strokes at 4--7\dg{} ended with the cue on the cloth or a rail more
often than strokes at 7--10\dg. The retreat after the stroke ends 10\,cm instead of 5\,cm above the address point, and
the kinematic check covers the return from there. The cloth is modelled with the same collision shapes as in the full
games.

\begin{figure}[t]
\centering
\includegraphics[width=\columnwidth]{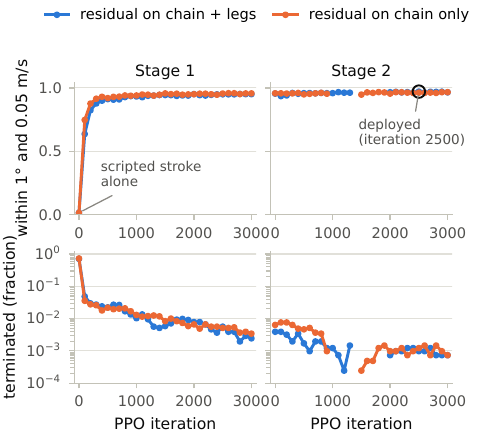}
\caption{\textbf{Striker learning curves} on the held-out start states (4096 strokes each). Top: valid hits within 1\dg{} and
0.05\,m/s without termination. Bottom: terminations (log scale). Stage~1 starts from the scripted stroke (iteration
0); stage~2 starts from the best stage-1 checkpoints. Gaps are evaluations missing from our records.}
\label{fig:s-learning}
\end{figure}

\noindent\textbf{Checkpoint selection.} Every 100 iterations, we run the evaluation of \cref{sec:setup} and keep the checkpoint with
the highest rate within 1\dg{} and 0.05\,m/s minus the termination rate. The deployed checkpoint (stage 2, iteration
2500) was chosen this way, so its row in \cref{tab:striker} is slightly optimistic. The last three evaluations of the same run
(iterations 2800--3000) are as precise: 96.8\% within 1\dg{} and 0.05\,m/s, median errors of 0.11\dg{} and 4.7\,mm/s,
and 0.07\% terminations (\cref{tab:s-striker}). \cref{fig:s-learning} shows the learning curves.

\begin{table*}[t]
\caption{\textbf{All striker evaluations} on held-out start states (each row averages three evaluations of 4096 strokes;
one evaluation at 0 and 0.1k). $\le$0.5\dg: valid hits with $|e_\psi|\le0.5\dg$ and $|e_v|\le0.03$\,m/s and no termination.
Cue contact: the cue touches anything but the cue ball. Exit: the exit conditions hold at the end of the stroke. Other
columns as in \cref{tab:striker}.}
\label{tab:s-striker}
\centering
\footnotesize
\setlength{\tabcolsep}{4.5pt}
\begin{tabular}{@{}llccccccccc@{}}
\toprule
 & & Valid & $\le$1\dg & $\le$0.5\dg & \multicolumn{2}{c}{$|e_\psi|$ (\dg)} & $|e_v|$ med. & Term. & Cue contact & Exit \\
\cmidrule(lr){6-7}
Policy & Iter. & (\%) & (\%) & (\%) & med. & p90 & (mm/s) & (\%) & (\%) & (\%) \\
\midrule
Scripted stroke only & 0 & 11.0 & 1.5 & 0.5 & 1.27 & 3.58 & 20.5 & 70.75 & 79.35 & 13.5 \\
Stage 1, +legs & 0.1k & 80.0 & 63.6 & 24.7 & 0.63 & 1.22 & 19.6 & 4.83 & 6.52 & 76.7 \\
Stage 1, chain & 0.1k & 89.1 & 74.7 & 42.9 & 0.45 & 1.12 & 17.1 & 3.56 & 4.96 & 79.2 \\
Stage 1, +legs & 2.8--3k & 98.0 & 95.1 & 90.8 & 0.12 & 0.39 & 5.6 & 0.24 & 0.22 & 95.9 \\
Stage 1, chain & 2.8--3k & 98.3 & 95.5 & 92.2 & 0.11 & 0.33 & 4.3 & 0.37 & 0.40 & 96.8 \\
Stage 2, +legs$^\dagger$ & +2.4--2.6k & 98.5 & 96.6 & 94.0 & 0.10 & 0.31 & 5.2 & 0.11 & 0.07 & 97.1 \\
Stage 2, chain & +2.4--2.6k & 97.8 & 96.1 & 93.7 & 0.11 & 0.31 & 4.1 & 0.12 & 0.07 & 97.5 \\
Stage 2, +legs & +2.8--3k & 98.4 & 96.8 & 94.2 & 0.11 & 0.31 & 4.7 & 0.07 & 0.07 & 97.4 \\
Stage 2, chain & +2.8--3k & 98.2 & 96.4 & 94.0 & 0.11 & 0.32 & 4.0 & 0.11 & 0.06 & 97.6 \\
\bottomrule
\end{tabular}\\[2pt]
{\raggedright\scriptsize $^\dagger$Deployed (iteration 2500).\par}
\end{table*}

\begin{figure}[t]
\centering
\includegraphics[width=\columnwidth]{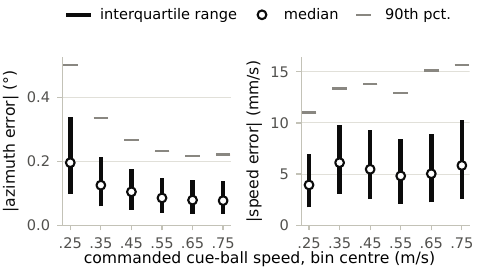}
\caption{\textbf{Precision across commanded speeds} (deployed striker, 12{,}288 strokes): absolute azimuth error
(left) and speed error (right) of valid hits. Bars: interquartile range; circles: median; ticks: 90th percentile.}
\label{fig:speed}
\end{figure}

\section{Experiment Details}
\label{sec:s-exp}
\subsection{Training Design of the Striking Policy}
\label{sec:s-design}
\noindent\textbf{Versions.} All runs use the stage-2 task, rewards, observations, start-state banks and PPO settings of
\cref{sec:s-striker}, start from a zero-initialized output layer at level L0 and train for 4000 iterations, about the
training history of the deployed policy (1400 + 2500 iterations); only the chain command differs. With feed-forward
(ours), the chain receives the scripted position and velocity targets and the feed-forward torques, plus $0.05\,a$.
Without feed-forward, the velocity targets and torques are zero. Without the scripted stroke, the chain targets are the standing
posture plus $0.5\,a$, with actions clipped to $\pm4$, or $\pm2$\,rad, and then to the joints' soft limits; the
scripted stroke moves the shoulder pitch and the elbow up to 1.29\,rad from the standing posture, and the arm sags by
about 0.1--0.2\,rad without feed-forward, so this range covers the stroke. In every version, the legs follow the
frozen walking policy plus $0.05\,a$. The seeds 20261030--20261033 set the network initialization, the
randomization and the shot sampling; the held-out start states and their random seed are those of \cref{sec:setup}. Each run
took 5.0--8.3\,h on one RTX 4090 or 5090.

\noindent\textbf{Criteria fixed before the runs.} We fixed three criteria on the block means over iterations
3.8--4k: (1)~without the scripted stroke, the policy stays below the 11\% valid hits of the scripted stroke alone; (2)~on every seed, removing
feed-forward lowers the share of strokes within 0.5\dg{} and 0.03\,m/s by at least 0.20 against the same seed with
feed-forward; (3)~with feed-forward, this share is at least 0.90 on every seed. All three held: (1)~0\% on both
seeds; (2)~differences of 0.41, 0.94, 0.45 and 0.45; (3)~0.93--0.95. \Cref{tab:s-design} lists every run. Of the 186
terminations in the last evaluation of the first seed without feed-forward, 88 were cue contacts with the cloth during the
follow-through.

\begin{table}[t]
\caption{\textbf{Training-design runs per seed} (block means over iterations 3.8--4k, 12{,}288 held-out strokes per
run). Exit: the exit conditions hold at the end of the stroke. $e_v$: median signed speed error of valid hits
commanded at 0.7--0.8\,m/s. L1, L2: first logged iteration at that level (logged every 25 iterations). FF:
feed-forward. Other columns as in \cref{tab:design}.}
\label{tab:s-design}
\centering
\footnotesize
\setlength{\tabcolsep}{2pt}
\begin{tabular}{@{}lccccccccc@{}}
\toprule
 & & Valid & $\le$1\dg & $\le$0.5\dg & Term. & Exit & $e_v$ & & \\
Version & Seed & (\%) & (\%) & (\%) & (\%) & (\%) & (mm/s) & L1 & L2 \\
\midrule
Ours & 1 & 98.9 & 97.3 & 95.0 & 0.08 & 97.2 & $-$4 & 250 & 250 \\
 & 2 & 98.1 & 96.4 & 93.8 & 0.17 & 97.6 & $-$3 & 225 & 250 \\
 & 3 & 97.4 & 96.4 & 93.3 & 0.01 & 97.7 & $-$3 & 225 & 250 \\
 & 4 & 98.0 & 95.9 & 93.7 & 0.24 & 96.2 & $-$5 & 250 & 250 \\
\midrule
w/o FF & 1 & 94.0 & 77.9 & 54.4 & 5.59 & 84.9 & $-$37 & 2125 & 2450 \\
 & 2 & 7.6 & 0.0 & 0.0 & 28.58 & 68.0 & $-$515 & -- & -- \\
 & 3 & 95.5 & 67.9 & 48.4 & 15.16 & 74.6 & $-$28 & 1925 & 2250 \\
 & 4 & 93.6 & 71.3 & 48.8 & 8.90 & 85.9 & $-$51 & 1900 & 2525 \\
\midrule
w/o script & 1 & 0.0 & 0.0 & 0.0 & 11.26 & 0.0 & $-$$-$ & -- & -- \\
 & 2 & 0.0 & 0.0 & 0.0 & 0.02 & 0.0 & $-$$-$ & -- & -- \\
\bottomrule
\end{tabular}
\end{table}

\subsection{Full Games}
\label{sec:s-racks}
\noindent\textbf{Time limits.} A walk lasts at most 25\,s; a robot that is then within 5\,cm and 5\dg{} of its target still
goes on to the kinematic check from where it stands, and any other robot replans. A stroke lasts at most 12\,s, and
the balls must come to rest within 20\,s. After each arrival, the shot is checked again from the actual pelvis pose.
On the held-out layouts, 8444 walks reached this check, 8439 of them within the time limit, and 8.1\% failed it,
mostly in the inverse kinematics; the planner then chose again from where the robot stood.

\noindent\textbf{Outcomes.} \cref{tab:s-ends} lists how the games ended for every version. For the full system on the
held-out layouts, the 3438 pot attempts were played at 0.5\,m/s (2118), 0.4\,m/s (1061) and 0.3\,m/s (259). Of the 99 games that ended in a scratch, 56 ended on a stroke into a cushion less than 8\,cm
from the cue ball, 31 on a safety shot and 12 on a pot.

\begin{table*}[t]
\caption{\textbf{Game outcomes} per version (512 games each). Replans: games stopped after three replans in a row. Other: games with no playable shot, ended by a
fall, or stopped at the strike or time limit. Strikes and time: medians over cleared games.}
\label{tab:s-ends}
\centering
\footnotesize
\setlength{\tabcolsep}{8pt}
\begin{tabular}{@{}lcccccc@{}}
\toprule
Version & Cleared & Scratch & Replans & Other & Strikes & Time (s) \\
\midrule
\multicolumn{7}{@{}l}{Held-out layouts 512--1023} \\
PoolBot (full) & 405 & 99 & 0 & 8 & 15 & 179 \\
w/o kinematic check in planning & 285 & 79 & 134 & 14 & 15 & 182 \\
w/o 4\,cm clearance & 332 & 161 & 2 & 17 & 15 & 180 \\
w/o rail-aware elevation & 344 & 140 & 10 & 18 & 14 & 175 \\
Scored w/o launch errors & 403 & 97 & 2 & 10 & 17 & 208 \\
\midrule
\multicolumn{7}{@{}l}{Development layouts 0--511} \\
PoolBot (full) & 398 & 103 & 1 & 10 & 15 & 179 \\
\bottomrule
\end{tabular}
\end{table*}

\begin{table*}[t]
\caption{\textbf{Paired comparisons} with PoolBot on the same 512 held-out layouts: games cleared by both, by PoolBot
only, by the other version only, and by neither; the difference in clear rate (other version minus PoolBot, in points)
with a 95\% bootstrap interval; and $p$, the chance of a split this uneven if both versions cleared games equally
often (two-sided exact McNemar test). Ideal launch: no robot; each planned launch is set on the cue ball directly.}
\label{tab:s-paired}
\centering
\footnotesize
\setlength{\tabcolsep}{6pt}
\begin{tabular}{@{}lcccccc@{}}
\toprule
Version & Both & PoolBot only & Other only & Neither & $\Delta$ (points) [95\% CI] & $p$ \\
\midrule
w/o kinematic check in planning & 235 & 170 & 50 & 57 & $-23.4$ [$-28.7$, $-18.0$] & $2{\times}10^{-16}$ \\
w/o 4\,cm clearance & 262 & 143 & 70 & 37 & $-14.3$ [$-19.7$, $-8.8$] & $6{\times}10^{-7}$ \\
w/o rail-aware elevation & 272 & 133 & 72 & 35 & $-11.9$ [$-17.4$, $-6.6$] & $2{\times}10^{-5}$ \\
Scored w/o launch errors & 319 & 86 & 84 & 23 & $-0.4$ [$-5.5$, 4.5] & 0.94 \\
\midrule
Ideal launch & 377 & 28 & 100 & 7 & $+14.1$ [10.0, 18.2] & $1{\times}10^{-10}$ \\
\quad + robot's launch errors & 374 & 31 & 100 & 7 & $+13.5$ [9.4, 17.8] & $1{\times}10^{-9}$ \\
\quad + planner's assumed errors & 322 & 83 & 84 & 23 & $+0.2$ [$-4.7$, 5.1] & 1.0 \\
\bottomrule
\end{tabular}
\end{table*}

\noindent\textbf{Cue ball against a cushion.} With our 3.3\,cm rails, a stroke away from a cue ball resting against a cushion keeps the
shaft 15\,mm from the rail at the minimum elevation of 7\dg{} only within about 2.5\dg{} of the cushion line. At
5\dg{} off the line it needs about 11\dg, at 10\dg{} about 20\dg, and beyond about 12.5\dg{} more than the striker's
maximum of 25\dg. Most strokes from such a cue ball are therefore played into that cushion, a case the striker never saw in training.

\subsection{Statistical Protocol}
\label{sec:s-stats}
Two versions are compared on the same layouts with a two-sided exact
McNemar test on the layouts that only one of them cleared, and the difference in clear rate with a 95\% bootstrap
interval over layouts (20{,}000 resamples). Before running each comparison, we wrote down the comparison, its test and
how we would read the result. This holds for every game comparison in \cref{tab:racks}, for the training-design and
reward runs of the striking policy, for the arrival-reward runs of the walking policy and for the arrival offsets.
The one exception is the removal of the 4\,cm clearance, which we added after the first results of the kinematic-check
removal and test on its own. The removals of the kinematic check and rail-aware elevation were planned in one group of three tests, and so
were the three ideal-launch replays; within each group, we correct the $p$-values for three tests with the Holm method, and every conclusion in the main text holds after this correction. \cref{tab:s-paired} lists the paired comparisons.

\end{document}